\pdfoutput=1
\documentclass[11pt,letterpaper]{article}
\usepackage{researchpreprint}

\hypersetup{
  pdftitle={QuadScan: Four-way prefix trees for hybrid language models},
  pdfauthor={Zachary A. Hampton and Bilal Khan},
  pdfsubject={Language modeling and streaming inference}
}
\newcommand{\smallRows}{%
QuadScan-Hybrid & 63.70 & 1.5 & 55.89 & 56.32 & 56.10 & 69.11 & 43.8 & 11,221 \\
RotCube-Hybrid & 63.61 & 1.5 & 59.26 & 59.56 & 59.41 & 76.05 & 135.7 & 9,062 \\
Gated RotCube & 63.69 & 1.5 & 59.50 & -- & 59.50 & 100.62 & 134.6 & 9,248 \\
GLA-Hybrid & 63.73 & 1 & 59.69 & -- & 59.69 & 60.58 & 83.2 & 12,216 \\
Rot-QuadScan & 63.70 & 1.5 & 59.72 & -- & 59.72 & 65.82 & 66.7 & 10,232 \\
RotPyramid-Hybrid & 63.70 & 1.5 & 59.82 & 60.63 & 60.22 & 75.50 & 128.6 & 9,057 \\
DeltaNet-Hybrid & 63.77 & 1 & 60.33 & -- & 60.33 & 61.20 & 36.5 & 14,178 \\
Diff-RotPyramid & 63.70 & 1.5 & 60.38 & -- & 60.38 & 72.38 & 117.9 & 9,152 \\
SWA-Hybrid & 63.69 & 1.5 & 59.99 & 61.49 & 60.74 & 61.32 & 116.4 & 9,589 \\
Coarse-only hybrid & 63.70 & 1.5 & 64.28 & -- & 64.28 & 227.11 & 130.1 & 9,139 \\
Dense & 63.69 & 1 & 70.78 & 71.41 & 71.10 & 195.95 & 111.7 & 9,359 \\
QuadScan & 63.70 & 1.5 & 84.71 & -- & 84.71 & 85.11 & 37.3 & 11,600 \\
RotPyramid & 63.70 & 1.5 & 90.27 & -- & 90.27 & 91.41 & 130.4 & 8,995 \\%
}
\newcommand{\mediumRows}{%
GLA-Hybrid & 123.64 & 1.5 & 34.43 & -- & 34.43 & 34.61 & 55.1 & 16,090 \\
QuadScan-Hybrid & 123.56 & 1.5 & 35.13 & -- & 35.13 & 44.78 & 41.8 & 14,599 \\
SWA-Hybrid & 123.55 & 1 & 35.84 & -- & 35.84 & 35.90 & 74.7 & 12,073 \\
RotCube-Hybrid & 123.55 & 1.5 & 36.44 & -- & 36.44 & 51.95 & 87.6 & 11,321 \\
Dense & 123.55 & 1.5 & 37.35 & -- & 37.35 & 63.53 & 73.5 & 11,715 \\
RotPyramid-Hybrid & 123.56 & 1 & 38.15 & -- & 38.15 & 61.05 & 85.7 & 11,322 \\%
}
\newcommand{\largeRows}{%
QuadScan-Hybrid & 352.75 & 0.6 & 57.05 & -- & 57.05 & 58.18 & 11.9 & 11,904 \\
GLA-Hybrid & 353.08 & 0.6 & 63.33 & -- & 63.33 & 63.72 & 16.5 & 11,869 \\
RotCube-Hybrid & 353.08 & 0.6 & 64.26 & -- & 64.26 & 79.35 & 30.2 & 11,853 \\
RotPyramid-Hybrid & 352.75 & 0.6 & 65.14 & -- & 65.14 & 79.34 & 29.4 & 11,885 \\
Dense & 352.72 & 0.6 & 71.33 & -- & 71.33 & 94.74 & 23.7 & 11,872 \\%
}
\newcommand{\longRows}{%
GLA-Hybrid & 123.64 & 1.5 & 25.68 & -- & 25.68 & 25.79 & 55.1 & 16,068 \\
SWA-Hybrid & 123.55 & 1 & 26.00 & -- & 26.00 & 26.00 & 74.5 & 12,078 \\
QuadScan-Hybrid & 123.56 & 1.5 & 26.52 & -- & 26.52 & 47.73 & 42.8 & 14,599 \\
Dense & 123.55 & 1.5 & 26.69 & -- & 26.69 & 80.24 & 73.5 & 11,716 \\%
}
\newcommand{\formalRows}{%
QuadScan & 100.0 & 37.4 & 33.6 & 90.1 & 79.1 & 77.7 & 95.5 & 12.1 & 1.7 \\
QuadScan-Hybrid & 100.0 & 26.1 & 21.2 & 90.9 & 70.4 & 67.9 & 95.3 & 13.8 & 2.4 \\
Dense & 98.9 & 14.7 & 9.1 & 90.0 & 36.6 & 30.1 & 93.2 & 13.9 & 2.6 \\
SWA-Hybrid & 98.9 & 16.1 & 10.5 & 89.0 & 65.9 & 63.0 & 91.7 & 13.4 & 2.2 \\
GLA-Hybrid & 100.0 & 16.2 & 10.6 & 84.5 & 36.9 & 31.1 & 87.4 & 12.9 & 2.3 \\
RotCube-Hybrid & 100.0 & 13.4 & 8.0 & 88.6 & 56.4 & 53.0 & 83.8 & 11.0 & 1.0 \\
RotPyramid-Hybrid & 100.0 & 14.1 & 8.6 & 90.2 & 59.5 & 56.2 & 86.9 & 12.1 & 1.6 \\
Rot-QuadScan & 100.0 & 22.3 & 17.2 & 92.8 & 63.1 & 59.5 & 87.5 & 11.8 & 1.4 \\
SharedPyramid & 98.6 & 35.3 & 31.1 & 89.2 & 77.4 & 75.8 & 87.5 & 13.0 & 2.3 \\
DeltaNet-Lite & 99.8 & 30.6 & 25.9 & 84.9 & 75.4 & 74.1 & 95.4 & 18.0 & 6.9 \\
GRU & 100.0 & 38.8 & 34.8 & 98.5 & 90.5 & 89.5 & 99.9 & 84.9 & 82.8 \\%
}
\newcommand{\probeSummary}{%
QuadScan & 37.4 $\pm$ 2.6 & 79.1 $\pm$ 0.4 & 12.1 $\pm$ 0.9 \\
QuadScan-Hybrid & 26.1 $\pm$ 1.0 & 70.4 $\pm$ 0.6 & 13.8 $\pm$ 0.1 \\
Dense & 14.7 $\pm$ 0.3 & 36.6 $\pm$ 0.2 & 13.9 $\pm$ 0.2 \\
SWA-Hybrid & 16.1 $\pm$ 0.8 & 65.9 $\pm$ 2.4 & 13.4 $\pm$ 0.2 \\
GLA-Hybrid & 16.2 $\pm$ 1.0 & 36.9 $\pm$ 1.0 & 12.9 $\pm$ 1.2 \\
DeltaNet-Lite & 30.6 $\pm$ 3.7 & 75.4 $\pm$ 1.4 & 18.0 $\pm$ 1.5 \\
GRU & 38.8 $\pm$ 3.7 & 90.5 $\pm$ 0.1 & 84.9 $\pm$ 12.9 \\%
}
\newcommand{\dyckStratRows}{%
QuadScan & 38.1 & 40.7 & 35.4 & 29.8 & 26.8 & 13.7 & 85.3 \\
QuadScan-Hybrid & 26.1 & 28.6 & 23.5 & 19.0 & 15.4 & 9.6 & 74.8 \\
Dense & 14.6 & 15.7 & 13.6 & 8.9 & 4.8 & 6.0 & 61.8 \\
SWA-Hybrid & 16.2 & 17.2 & 15.2 & 7.9 & 3.7 & 2.0 & 60.4 \\
GLA-Hybrid & 16.4 & 17.3 & 15.5 & 8.2 & 4.0 & 2.4 & 62.5 \\
RotCube-Hybrid & 13.4 & 15.1 & 11.6 & 7.6 & 4.0 & 3.5 & 60.3 \\
RotPyramid-Hybrid & 14.0 & 15.7 & 12.3 & 8.4 & 4.6 & 3.6 & 63.8 \\
Rot-QuadScan & 22.0 & 24.6 & 19.4 & 13.0 & 9.4 & 6.8 & 65.8 \\
SharedPyramid & 35.8 & 39.0 & 32.5 & 26.7 & 23.4 & 9.3 & 79.1 \\
DeltaNet-Lite & 26.2 & 28.1 & 24.3 & 21.6 & 18.0 & 13.4 & 84.2 \\
GRU & 34.5 & 36.3 & 32.6 & 26.7 & 23.4 & 12.9 & 81.5 \\%
}
\newcommand{\branchingRows}{%
Binary hybrid (Triton) & 57.05 & 78.60 & 23,059 & 72.3 & 12,272.4 \\
QuadScan-Hybrid (Triton) & 56.51 & 77.42 & 43,695 & 38.1 & 11,209.8 \\%
}
\newcommand{\seedRows}{%
2 & 56.693 & 56.292 & 71.468 & 68.618 & 54.767 & 53.360 & 72.34 & 38.43 \\
3 & 57.530 & 56.533 & 85.573 & 81.424 & 55.690 & 53.586 & 71.85 & 38.32 \\
4 & 57.288 & 56.586 & 74.790 & 87.612 & 55.250 & 53.498 & 72.68 & 37.91 \\
5 & 56.637 & 56.450 & 81.576 & 77.843 & 54.703 & 53.511 & 71.85 & 38.23 \\
6 & 57.085 & 56.706 & 79.606 & 71.622 & 54.730 & 53.569 & 72.69 & 37.84 \\%
}
\newcommand{\attributionRows}{%
Different kernels (PyTorch vs. Triton) & 18,133 $\pm$ 14 & 44,067 $\pm$ 13 & 451.8 & 185.9 & 2.43$\times$ & 1,391 \\
Matched eager PyTorch ref & 18,666 $\pm$ 49 & 27,241 $\pm$ 144 & 438.9 & 300.7 & 1.46$\times$ & 1,377 \\
Matched symmetric Triton & 23,358 $\pm$ 140 & 44,067 $\pm$ 13 & 350.7 & 185.9 & 1.89$\times$ & 1,064 \\
Matched \texttt{torch.compile} & 87,552 $\pm$ 983 & 109,883 $\pm$ 75 & 93.6 & 74.6 & 1.26$\times$ & 586 \\%
}
\newcommand{\scalingRows}{%
64M pure tree (12:0), 4K, $B=2$ & 19,320 & 36,923 & 1.91$\times$ & 1,269 \\
64M hybrid (10:2), 1K, $B=8$ & 26,984 & 49,932 & 1.85$\times$ & 1,063 \\
64M hybrid (10:2), 4K, $B=2$ & 22,979 & 43,056 & 1.87$\times$ & 1,063 \\
64M hybrid (10:2), 8K, $B=1$ & 21,317 & 37,679 & 1.77$\times$ & 1,062 \\
64M hybrid (10:2), 16K, $B=1$, ckpt & 21,393 & 42,894 & 2.01$\times$ & $-2$ \\
64M hybrid (10:2), 4K, $B=1$ & 11,716 & 23,232 & 1.98$\times$ & 536 \\
124M hybrid (10:2), 4K, $B=2$ & 22,602 & 41,799 & 1.85$\times$ & 1,620 \\
355M hybrid (22:2), 4K, $B=1$, ckpt & 2,932 & 5,694 & 1.94$\times$ & 5 \\%
}
\newcommand{\mediumMemory}{%
1 & 1K & 128 & 40.8 & 7.0 & 10.6 & 7.7 & 315 & 285 & 284 & 290 \\
1 & 4K & 128 & 148.8 & 25.1 & 28.6 & 25.7 & 484 & 373 & 372 & 407 \\
1 & 16K & 128 & 580.8 & 97.1 & 100.5 & 97.7 & 1,182 & 728 & 734 & 879 \\
1 & 32K & 128 & 1,156.8 & 193.1 & 196.6 & 193.7 & 2,112 & 1,202 & 1,216 & 1,507 \\
8 & 4K & 128 & 1,190.2 & 200.4 & 228.4 & 205.9 & 2,152 & 1,232 & 1,288 & 1,518 \\
8 & 16K & 128 & 4,646.2 & 776.7 & 804.4 & 781.9 & 7,723 & 4,072 & 4,315 & 5,278 \\
8 & 32K & 128 & 9,254.2 & 1,544.7 & 1,572.4 & 1,549.9 & 15,150 & 7,851 & 8,350 & 10,290 \\
32 & 4K & 64 & 4,689.0 & 789.7 & 901.5 & 811.5 & 7,772 & 4,167 & 4,389 & 5,308 \\
32 & 16K & 64 & \textsc{oom} & 3,094.9 & 3,205.5 & \textsc{oom} & \textsc{oom} & 15,519 & 16,490 & \textsc{oom} \\%
}
\newcommand{\mediumSpeed}{%
1 & 1K & 128 & 162.5 & 11.2 & 126.9 & 76.3 & 171 & 85 & 172 & 131 \\
1 & 4K & 128 & 337.6 & 38.3 & 414.3 & 242.6 & 173 & 85 & 171 & 131 \\
1 & 16K & 128 & 222.0 & 132.1 & 348.4 & 219.9 & 172 & 85 & 172 & 131 \\
1 & 32K & 128 & 149.3 & 187.9 & 276.1 & 183.6 & 171 & 84 & 173 & 131 \\
8 & 4K & 128 & 309.0 & 219.8 & 313.6 & 216.2 & 1,333 & 674 & 1,341 & 1,009 \\
8 & 16K & 128 & 212.0 & 228.2 & 283.4 & 197.9 & 1,196 & 673 & 1,356 & 1,014 \\
8 & 32K & 128 & 153.2 & 217.5 & 260.7 & 186.6 & 680 & 673 & 1,353 & 1,010 \\
32 & 4K & 64 & 303.0 & 243.3 & 305.9 & 208.9 & 4,126 & 2,663 & 5,264 & 3,932 \\
32 & 16K & 64 & \textsc{oom} & 236.4 & 284.5 & \textsc{oom} & \textsc{oom} & 2,662 & 5,280 & \textsc{oom} \\%
}
\newcommand{\largeMemory}{%
1 & 4K & 128 & 396.8 & 33.8 & 44.1 & 35.8 & 1,198 & 855 & 855 & 897 \\
1 & 16K & 128 & 1,548.8 & 129.9 & 140.1 & 131.8 & 2,704 & 1,330 & 1,338 & 1,526 \\
8 & 4K & 128 & 3,174.0 & 270.5 & 352.5 & 286.5 & 4,793 & 2,039 & 2,115 & 2,386 \\
8 & 16K & 64 & 12,342.0 & 1,035.4 & 1,116.5 & 1,050.5 & 16,814 & 5,824 & 6,149 & 7,398 \\
16 & 16K & 64 & \textsc{oom} & 2,070.8 & 2,233.0 & 2,101.0 & \textsc{oom} & 10,955 & 11,606 & 14,104 \\%
}
\newcommand{\largeSpeed}{%
1 & 4K & 128 & 125.3 & 17.5 & 146.4 & 101.9 & 88 & 41 & 90 & 66 \\
1 & 16K & 128 & 76.8 & 60.6 & 116.8 & 73.2 & 88 & 41 & 88 & 66 \\
8 & 4K & 128 & 102.9 & 75.8 & 104.0 & 71.9 & 683 & 326 & 687 & 502 \\
8 & 16K & 64 & 74.6 & 79.8 & 100.4 & 69.6 & 473 & 322 & 691 & 500 \\
16 & 16K & 64 & \textsc{oom} & 81.4 & 100.5 & 69.8 & \textsc{oom} & 655 & 1,395 & 1,010 \\%
}

\begin{document}
\setlength{\abovedisplayskip}{6pt plus 2pt minus 2pt}
\setlength{\belowdisplayskip}{6pt plus 2pt minus 2pt}
\preprinttitle{QuadScan: Four-way prefix trees\\for hybrid language models}
  {Zachary A. Hampton and Bilal Khan}
  {School of Computer Science and Engineering, California State University, San Bernardino\\
   \{Zachary.Hampton, Bilal.Khan\}@csusb.edu}

\begin{abstract}
During autoregressive generation, a dense Transformer typically maintains a key and value pair for each preceding token in each of its attention layers.
We study whether a language model can replace most global attention layers with a tree of learned summaries.
QuadScan is a sequence layer that recursively combines four adjacent spans into a learned summary using local causal attention, and a second pass provides each position with a representation of the tokens preceding it.
On the single seed shared by all three 64M-parameter, 12-layer models after 100M FineWeb-Edu tokens, QuadScan-Hybrid (ten tree layers and two global attention layers) achieved lower test perplexity than either the all-tree QuadScan model (twelve tree layers with local four-slot attention) or a dense Transformer (twelve global attention layers): 55.89 for QuadScan-Hybrid, 84.71 for QuadScan, and 70.78 for Dense.
Keeping the number and positions of the two global attention layers unchanged while training all layers from scratch, we compared binary and four-way trees across five paired seeds using symmetric fused Triton attention kernels for both models.
At the 4,096-token training length, the four-way hybrid lowered test perplexity by 0.53 points on average (below our one-point practical threshold), used 1,062.5\,MiB less peak memory, and trained $1.90\times$ as fast.
In a separate matched timing benchmark under \texttt{torch.compile} execution, both models accelerate substantially and four-way throughput remains $1.26\times$ that of the binary hybrid ($109.9$ versus $87.6$ thousand tokens per second).
On two separately trained stack tasks (longer bracket and postfix arithmetic sequences), the all-tree model retained more accuracy than the hybrid as inputs grew.
During generation, reserving sequence capacity $C$ sets the tree height to $H=\lceil\log_4 C\rceil$ levels, and each tree layer stores five half-width vectors per tree level ($5H$ vectors per sequence). With eight 16K prompts, a 24-layer hybrid used 1.01\,GiB of cache, compared with 12.05\,GiB for the dense Transformer, primarily from keeping only two global attention layers while the tree state stayed below 1\% of total cache.
\end{abstract}
\begin{figure}[!htbp]
\centering
\includegraphics[width=\linewidth]{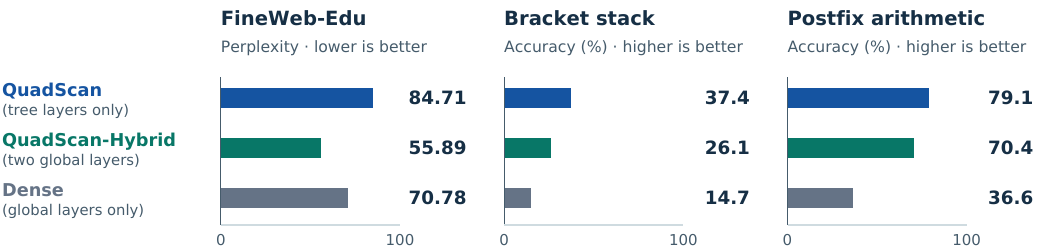}
\caption{\textbf{Two global layers change the ranking.} Left, test perplexity at 4,096 tokens after training 64M models on 100M tokens. We show seed 0, the seed common to all three designs. Center and right, accuracy at 512 tokens for brackets and 256 for arithmetic. These six-layer models trained on 32-token inputs. We average over three seeds.}
\label{fig:overview}
\end{figure}

\section{Introduction}
In a dense causal Transformer, each position can attend to all preceding positions~\citep{vaswani2017attention}. During generation it usually keeps a key and a value for each token in each layer (the KV cache). A hybrid pays that memory cost in just a few layers. What should the other layers remember?

A sliding window keeps the most recent tokens. A recurrent layer updates a state as each token arrives. A tree offers a third choice by representing recent tokens individually and earlier groups of tokens by learned summaries. For instance, at position 10 (starting from zero), the preceding tokens are represented by summaries of positions 0 to 3 and 4 to 7 and by the individual tokens at 8 and 9 (Figure~\ref{fig:prefix}).

Earlier work on learned prefix scans showed how a binary tree could build a separate summary for each position~\citep{yau2026psm,wang2026logdepthlm}. In QuadScan, we apply the same learned causal operator in both passes: on the upward pass it creates a summary of four spans, and on the return pass it computes a different context for each span.

We first compare three ways to use the same parameter budget. Dense uses global attention throughout, QuadScan uses only trees, and QuadScan-Hybrid replaces two tree layers with global attention. Other hybrids use sliding windows or recurrent updates in place of the trees.

How does merging four spans instead of two affect prediction and training cost? At 4,096 tokens, a binary tree has twelve levels and a four-way tree has six. We train both versions in the same hybrid under symmetric fused Triton kernels to measure perplexity, peak memory, and training time, and we run separate matched timing experiments across eager PyTorch, symmetric Triton, and \texttt{torch.compile} to separate branching-factor gains from attention-kernel fusion and execution backend (Section~\ref{sec:branching}).

Text and stacks place different demands on a model. A word may depend on a name mentioned far earlier. A closing bracket may expose a symbol buried beneath several more recent ones. We train separate models to track stacks and compose permutations, then test them on longer inputs.

During generation, we measure how much memory the trees add to the two global attention caches and how long each update takes. Overall, four-way grouping reduced training time relative to binary grouping, whereas the decrease in cache size relative to Dense came largely from keeping only two global attention layers.

\section{How QuadScan builds a prefix}\label{sec:prefix}
Each tree layer computes a context for every token using only earlier positions. One pass summarizes groups from the leaves up. A second pass sends each group the context that precedes it. All groups at a given level run in parallel.
\begin{figure}[!htbp]
\centering
\includegraphics[width=\linewidth]{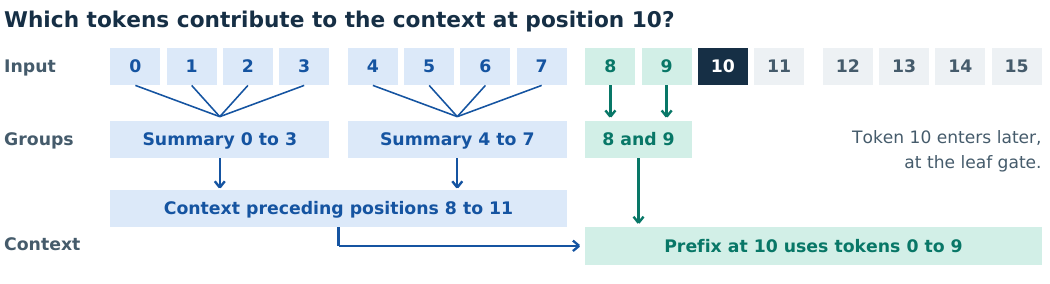}
\caption{\textbf{A two-level tree with zero-based positions.} To form the context at 10, the upper level combines the learned root context with summaries of the first two groups. The lower level adds information from positions 8 and 9. The summary of the group containing 10 cannot enter its own prefix.}
\label{fig:prefix}
\end{figure}

\paragraph{A shared four-slot operator.}
Let $z_t=W_{\rm in}\operatorname{RMSNorm}(x_t)$ be the projection of a width-$d$ token state to $d_t=d/2$. Each tree layer learns one operator $\Phi$ that maps four input vectors to four output vectors; we refer to each of these four positions ($0$ through $3$) as a slot. The operator applies causal self-attention across the four slots followed by a SwiGLU network, each with pre-normalization and a residual connection. Attention scores include a learned bias for each allowed pair of slots in each head. Therefore, the attention weight of slot 0 on itself is one without an added bias.

Here a tree level is one recursion stage within a single tree layer, whereas a network layer is one block in model depth. Within each tree layer, we reuse the same parameters of $\Phi$ across all tree levels as spans grow on the upward pass and on the return downward pass; different network layers learn separate parameter sets. We use fused Triton kernels for four-slot attention (and a symmetric two-slot kernel for the binary control) along with the product in the output gate.

The half-width projection leaves room for the feed-forward network outside the tree. Inside $\Phi$, the SwiGLU network uses hidden width $d_t=d/2$ (256 at 64M, 384 at 124M, 512 at 355M, and 96 in the six-layer supervised probes), contributing $3(d/2)^2$ weights. Combined with the projections into and out of the tree ($d^2$ weights in total), four-slot attention ($4(d/2)^2$), and the two gate projections ($2(d/2)^2$), the internal terms add $9(d/2)^2$ for a leading term of $3.25d^2$ per tree mixer.

\paragraph{Summaries travel up.}
Starting with the projected tokens, we group adjacent vectors into fours. For children $c_0,\ldots,c_3$, the parent summary is
\[
 u = \Phi([c_0,c_1,c_2,c_3])_3 .
\]
Slot 3 can attend to all four children. At each level we pad only the final incomplete group on the right with zero vectors, with no separate key mask. Repeating this step gives $H=\lceil\log_4 N\rceil$ levels for $N$ tokens, six at length 4,096. For example, on a five-token input $(c_0,\ldots,c_4)$ ($H=2$), the first upward level pads the second group with zeros to form $[c_0,c_1,c_2,c_3]\to u_0$ and $[c_4,0,0,0]\to u_1$, and the second upward level pads $[u_0,u_1,0,0]\to u_{\rm root}$. That final root summary $u_{\rm root}$ is discarded because the downward pass always starts from the learned root vector $r$. On the return pass, the upper level computes $\Phi([r,u_0,u_1,0])=[q_0,q_1,q_2,q_3]$ and slices to $[q_0,q_1]$; by causality, $q_0$ attends only to $r$ and $q_1$ attends only to $[r,u_0]$, so neither reads the partial summary $u_1$ or any zero pad, and $q_2,q_3$ are discarded. At the leaf level, $\Phi([q_1,c_4,0,0])=[p_4,p_5,p_6,p_7]$ is sliced to $p_4$; again by causality, slot 0 ($p_4$) depends only on $q_1$, and the padded outputs $p_5,p_6,p_7$ are discarded. Thus neither a partial summary nor a zero-padded slot can affect any valid token output.

The number of groups falls by a factor of four at each complete level ($N/4 + N/16 + \dots + 1 = (N-1)/3$ for a complete four-way tree). At fixed width the two passes take $O(N)$ work and $O(\log N)$ parallel depth. The hybrid retains the quadratic attention work of its two global layers.

\paragraph{Contexts travel down.}
The downward pass starts from a learned root vector. Given the context $p$ that precedes a group, one call computes all four child contexts:
\[
 [p_0,p_1,p_2,p_3]=\Phi([p,c_0,c_1,c_2]).
\]
Shifting the inputs by one slot keeps each child out of its own context. Slot $j$ sees $p$ and only the children before $j$. The learned root contains no input tokens. By induction, each context depends only on positions before its span.

The token at $t$ enters the output through a gate:
\[
 y_t=W_{\rm out}\!\left[p_t+\operatorname{SiLU}(W_p p_t)
                          \odot W_x z_t\right].
\]
Here $\odot$ denotes the elementwise (Hadamard) product in $\mathbb{R}^{d_t}$. The projection $W_p\in\mathbb{R}^{d_t\times d_t}$ maps the prefix context $p_t$ through $\operatorname{SiLU}$ to form a multiplicative gate, while $W_x\in\mathbb{R}^{d_t\times d_t}$ projects the current token representation $z_t$; their elementwise product is added residually to $p_t$ before $W_{\rm out}$ projects back to width $d$. For position 10 in Figure~\ref{fig:prefix}, the gate combines the current token with information from positions 0 through 9. The surrounding residual block adds $y_t$ to $x_t$ and applies its own feed-forward network.

\paragraph{Relationship to learned scans.}
The prefix scan of \citet{blelloch1990prefix} supplies the two-pass schedule. Earlier learned prefix models use binary trees with distinct operators: Transformer-PSM~\citep{yau2026psm} learns a binary merge of two chunks with bidirectional attention and adds a separate causal prediction module, \citet{wang2026logdepthlm} use a gated binary composition for language modeling, and Log-Linear Attention~\citep{guo2026loglinear} organizes earlier spans with a Fenwick tree using an associative linear state. Unlike Transformer-PSM's separate bidirectional merge and causal predictor, QuadScan merges four spans at once and reuses a single causal four-slot operator with shifted inputs across both the upward merge and the downward context pass inside a two-global-layer hybrid.

Combining the same tokens in different groupings can produce different summaries. Even the leftmost child receives a learned transformation of $p$. Consequently the tree height $H$ is part of the computation, and changing $H$ can change predictions for the same prefix. Across our experiments, language-model training and 4K scoring use $H=6$ ($4^6=4{,}096$), whereas full-sequence 8K and 16K scoring use $H=7$ ($4^6 < 8{,}192 \le 16{,}384 = 4^7$). In the supervised probes, length-32 training and length-64 scoring use $H=3$, lengths 128 and 256 use $H=4$, and length 512 uses $H=5$. Zero-shot downstream evaluations sort examples by length and pad each batch to a multiple of four, so $H=\lceil\log_4 L_{\rm batch}\rceil$ can vary across batches. During streaming decoding, we fix $H=\max(6,\lceil\log_4 C\rceil)$ for reserved capacity $C=N+G+8$ ($H=6$ at 1K prompts, $H=7$ at 4K, and $H=8$ at 16K and 32K).

\section{Tree and attention layers in language models}
We train causal language models on the same shuffled FineWeb-Edu token stream for each seed~\citep{penedo2024fineweb}. We adjust the outer SwiGLU feed-forward width to keep parameter counts within 0.2\% of Dense at each size (exact widths for every architecture and scale appear in Table~\ref{tab:archconfig}, Appendix~\ref{app:lm}). We match training tokens at the same training-token budget within each comparison and measure the time each model takes.

\paragraph{What changes between models.}
Dense uses PyTorch scaled dot-product attention with rotary position embeddings (RoPE; \citealp{su2024rope}). All global attention layers in Dense and every hybrid (as well as the sliding-window layers in SWA-Hybrid) use identical standard RoPE with base frequency $\theta=10{,}000$, no frequency scaling, no absolute positional encodings, and no test-time context-extension method; tree layers use learned slot biases rather than RoPE. Following earlier work on mixing a small number of attention layers with alternative sequence mixers~\citep{fu2023h3,bae2026hybrid,takashita2026rotcube}, each hybrid keeps two global attention layers at zero-based indices $\lfloor L/3\rfloor$ and $\lfloor 2L/3\rfloor$ (indices 4 and 8 at 12 layers; 8 and 16 at 24 layers). This divides the stack into three roughly equal segments while bounding global KV cache to one-sixth (at 12 layers) or one-twelfth (at 24 layers) of a dense model; we did not sweep global-layer count or placement.

The sliding-window attention (SWA)-Hybrid uses a 128-token sliding window in the remaining layers. The gated linear attention (GLA)-Hybrid uses a recurrent matrix with one input-dependent scalar decay per head (computed at each token by a learned linear projection and sigmoid, rather than fixed after training), a scalar variant of gated linear attention~\citep{yang2024gla}. QuadScan-Hybrid uses the tree in Section~\ref{sec:prefix}. Appendix~\ref{app:lm} gives the configuration table, training protocol, and results by model size.

\paragraph{The 100M-token experiments.}
In our initial 64M comparison, the hybrid improved on both the pure tree and Dense (Figure~\ref{fig:overview}). Across both shared seeds (seeds 0 and 1), QuadScan-Hybrid had lower test perplexity than Dense, averaging 56.10 compared with 71.10 for Dense. The next closest of the 13 designs used rotating shifts and scored 59.41 (RotCube-Hybrid; Table~\ref{tab:lmfull}).

At 355M parameters, QuadScan-Hybrid reached 57.05, ahead of GLA-Hybrid at 63.33 and Dense at 71.33. This comparison used one seed per model. The tree hybrid trained at 11.9 thousand tokens per second, about half the dense rate.

\begin{figure}[!htbp]
\centering
\includegraphics[width=\linewidth]{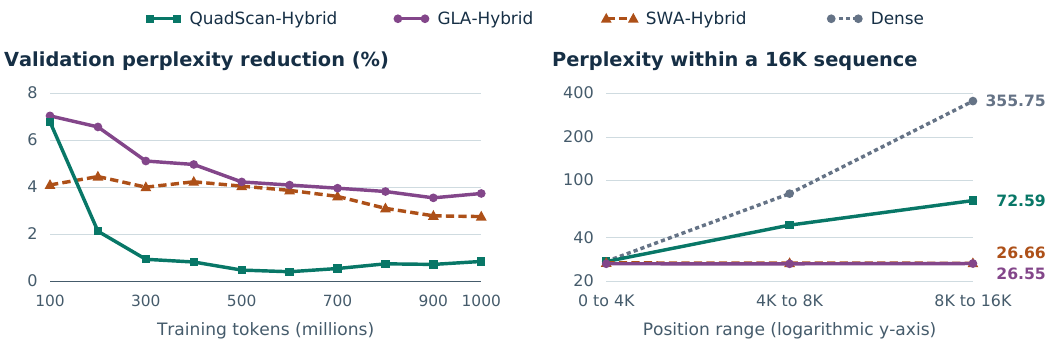}
\caption{\textbf{The 124M models during and after 1B tokens of training.} Left, the percentage reduction in validation perplexity relative to Dense ($100\times(\mathrm{PPL}_{\text{Dense}} - \mathrm{PPL}_{\text{model}})/\mathrm{PPL}_{\text{Dense}}$) at each checkpoint. Right, test perplexity in successive portions of the same 16K inputs, on a log scale. The two nearly overlapping curves belong to SWA-Hybrid and GLA-Hybrid.}
\label{fig:language}
\end{figure}

\noindent\textbf{A longer training run.}
We trained four 124M models from scratch for 1B tokens each. The tree hybrid's validation perplexity was 6.8\% below Dense at 100M tokens. By 1B that gap had narrowed to 0.8\% (Figure~\ref{fig:language}). GLA-Hybrid finished with the lowest test perplexity, followed by SWA-Hybrid (Table~\ref{tab:long}).

\noindent\textbf{Beyond the training window.}
All models trained at 4K. On the last 8,192 positions of 16K inputs, test perplexity was 72.59 for QuadScan-Hybrid and 355.75 for Dense, compared with 26.66 for SWA-Hybrid and 26.55 for GLA-Hybrid, both of which stayed close to their 4K scores. These measurements describe next-token prediction at later positions. They do not measure retrieval of specific distant tokens.

\begin{table}[!htb]
\caption{\textbf{Test perplexity after 1B tokens.} Each row is one run. The 4K full column covers all positions. The 8K and 16K columns cover the second half of inputs of each length. Training rate is in thousands of tokens per second.}\label{tab:long}
\centering\small
\setlength{\tabcolsep}{4pt}
\begin{tabular*}{0.94\linewidth}{@{\extracolsep{\fill}}lrrrr@{}}
\toprule
Model & 4K full & 8K last 4K & 16K last 8K & Training rate\\
\midrule
QuadScan-Hybrid & 26.52 & 47.73 & 72.59 & 42.8\\
Dense & 26.69 & 80.24 & 355.75 & 73.5\\
SWA-Hybrid & 26.00 & 26.00 & 26.66 & \textbf{74.5}\\
GLA-Hybrid & \textbf{25.68} & \textbf{25.79} & \textbf{26.55} & 55.1\\
\bottomrule
\end{tabular*}
\end{table}

The ranking also varied by downstream task. QuadScan-Hybrid had the highest observed accuracy on LAMBADA and the HellaSwag subset (Table~\ref{tab:downstream}), Dense on ARC-Easy, and GLA-Hybrid on WinoGrande. Appendix~\ref{app:probes} reports all four scores and the evaluation procedure.

\section{Does four-way branching help?}\label{sec:branching}
We built a binary version of QuadScan-Hybrid and trained both models on FineWeb-Edu across five held-out paired seeds (using seed 0 for learning-rate selection and seeds 2 through 6 for evaluation) with symmetric fused Triton attention kernels for both architectures. Within each pair, both models saw the same 100M tokens in the same order. We varied only the branching factor in the ten tree layers while keeping the two global attention layers, model width, training data, and optimizer schedule identical.

\begin{figure}[!htbp]
\centering
\includegraphics[width=\linewidth]{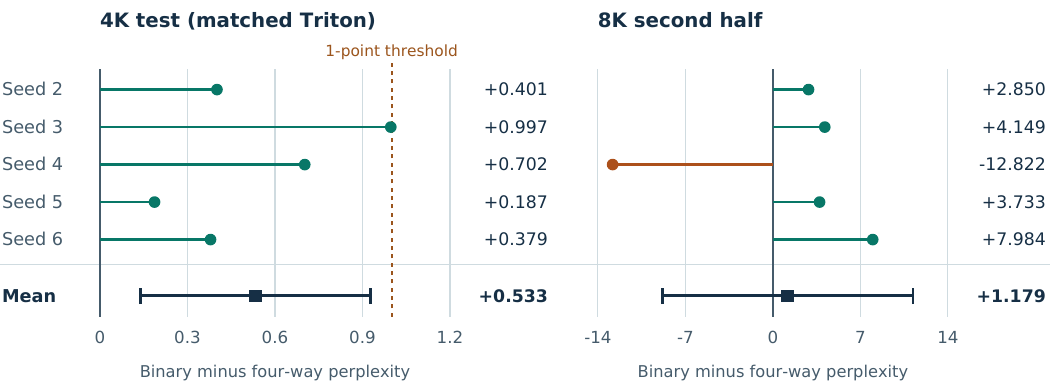}
\caption{\textbf{Difference in test perplexity within each matched-Triton seed pair.} We subtract the four-way score from the binary score. Positive values favor QuadScan-Hybrid. The bottom row shows the mean and its paired 95\% $t$-interval. The panels use different scales. The dashed line marks the prespecified threshold for the mean 4K improvement.}
\label{fig:branching}
\end{figure}

\paragraph{What changes in the tree.}
The binary operator summarizes $[c_0,c_1]$ on the way up. On the way down it takes $[p,c_0]$ and returns two contexts. Both versions use the same causal attention rule, learned root, half-width workspace, fused bilinear leaf gate, and fused Triton group attention. In a pre-flight exact IEEE FP32 check (TF32 disabled) against PyTorch references on shapes $(64, a, 3, 4, D_h)$ for $a\in\{2,4\}$ and $D_h\in\{48,64\}$ (one random trial per head dimension), maximum absolute error stayed below $10^{-5}$ forward and $10^{-4}$ backward (observed maxima: $5.96\times 10^{-7}$ forward, $1.01\times 10^{-6}$ input gradient, and $1.05\times 10^{-5}$ bias gradient for binary; $7.15\times 10^{-7}$, $9.54\times 10^{-7}$, and $7.63\times 10^{-6}$ for four-way). The four-way version has 280 extra slot biases out of 63.7M parameters.

The binary control is a two-child version of our model. We chose this control to keep the rest of the design fixed, whereas a direct comparison with Transformer-PSM~\citep{yau2026psm} would also change the attention mask and prediction module.

\noindent\textbf{A small improvement at 4K.}
The four-way model had lower test perplexity in every pair (Figure~\ref{fig:branching}). The mean reduction was 0.533 points, with a sample standard deviation of 0.318 and a 95\% confidence interval of $[0.138,0.928]$. Although all five pairs favored four-way grouping and the interval excludes zero, both the mean and the entire 95\% interval remained below our prespecified one-point practical threshold.

\noindent\textbf{Beyond the training length.}
On the second half of 8K inputs, QuadScan-Hybrid scored better in four pairs, while seed 4 favored the binary model by 12.82 points. The mean difference was $+1.179$ points, with a 95\% interval of $[-8.84,11.20]$. As in our earlier PyTorch-binary sweep (Appendix~\ref{app:paired}), these runs leave the ordering at 8K uncertain.

\begin{table}[!htb]
\caption{\textbf{Matched-Triton paired 64M hybrids on FineWeb-Edu.} Means across five full 100M-token runs per model on an RTX 4090 with symmetric fused Triton attention kernels. The 4K and 8K columns report test perplexity. Training time excludes validation. Peak allocation over training and validation is shown to one decimal place; the unrounded paired mean difference is 1,062.5\,MiB (95\% interval $[1,058.7,1,066.3]$\,MiB).}\label{tab:branching}
\centering\small
\setlength{\tabcolsep}{4pt}
\begin{tabular*}{0.97\linewidth}{@{\extracolsep{\fill}}lrrrrr@{}}
\toprule
Model & 4K full & 8K last 4K & Tokens/s & Minutes & Peak MiB\\
\midrule
\branchingRows
\bottomrule
\end{tabular*}
\end{table}

\paragraph{What the shorter tree saves, and why.}
At 4K tokens, each pass processes $(4{,}096-1)/3 = 1{,}365$ four-child groups (5,460 token slots), compared with 4,095 groups (8,190 token slots) in the binary tree. Four-way grouping cuts tree-internal scan multiply-accumulates (MACs) by $1.50\times$ (50.2 versus 75.3 billion per sequence), cuts whole-model forward matrix work by 7.5\%, and halves sequential tree depth from 12 to 6 levels.

Across the five matched-Triton runs (Table~\ref{tab:branching}), training took 38.1 minutes per four-way run and 72.3 minutes per binary run, a paired $1.90\times$ throughput and wall-time speedup (95\% interval $[1.87\times,1.92\times]$) with 1,062.5\,MiB lower peak allocation ($[1,058.7,1,066.3]$\,MiB). At approximately equal cumulative forward matrix work, mean validation perplexity was 53.50 for four-way and 55.03 for binary, favoring four-way in all five pairs (Appendix~\ref{app:paired}).

\begin{figure}[!htbp]
\centering
\includegraphics[width=\linewidth]{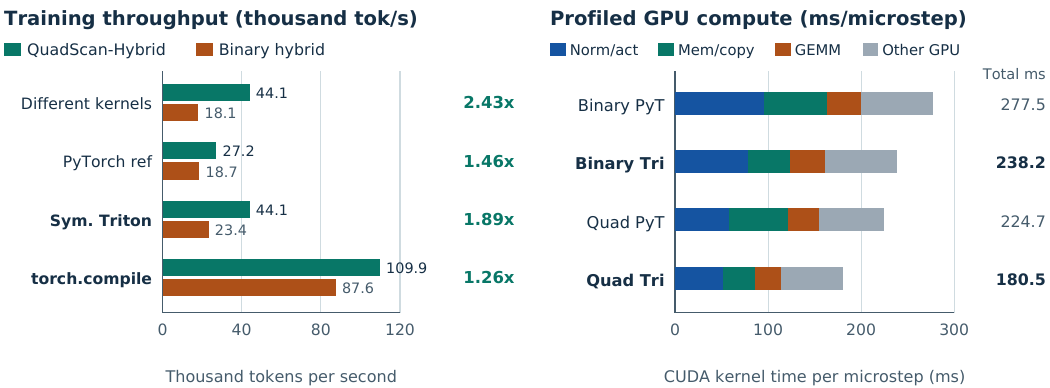}
\caption{\textbf{Separating branching-factor speedups from kernel choice and execution backend (64M, 4K).} Left, mean training throughput across different-kernel (PyTorch binary versus Triton four-way), matched eager PyTorch, matched symmetric Triton, and matched \texttt{torch.compile} backends; eager rows average five separate model rebuilds per cell, whereas \texttt{torch.compile} rows average five consecutive 16-update windows after one compilation. Right, \texttt{torch.profiler} GPU device time per eager microstep split by operation category (pure CUDA kernel time, excluding host and profiler wall overhead).}
\label{fig:attribution}
\end{figure}

To separate branching factor from attention-kernel fusion and execution backend, we ran a controlled attribution benchmark (Figure~\ref{fig:attribution}; full tables in Appendix~\ref{app:paired}). Reproducing our earlier different-kernel comparison (PyTorch binary attention versus Triton four-way attention) yields a $2.43\times$ speedup that factors into $1.89\times$ under symmetric eager Triton (71.5\% of the log-speedup) and $1.29\times$ from fusing binary attention (28.5\%).

Profiling identified the operations associated with the shorter execution time and explains why symmetric Triton reaches $1.89\times$ even though whole-model MACs drop 7.5\%. Summed GPU device time drops $1.32\times$ (180.5 versus 238.2\,ms per microstep), led by normalization/elementwise ($1.51\times$, 51.7 versus 78.0\,ms), memory/copy/padding ($1.35\times$, 34.0 versus 45.7\,ms), and GEMM time ($1.30\times$, 28.4 versus 37.0\,ms), while fused Triton attention takes under 1\% of GPU time (1.28 versus 1.65\,ms). Because eager execution walks 240 versus 120 tree levels across ten layers (48.5 versus 24.5 thousand profiler device-active events per microstep) and each microstep processes 8,192 tokens ($B=2, N=4{,}096$; four microsteps per 32,768-token update), dividing 8,192 tokens by 23,358 and 44,067 tokens per second gives effective unprofiled microstep times of 350.7\,ms for binary versus 185.9\,ms for four-way (Table~\ref{tab:attribution}), reflecting extra host-dispatch overhead beyond GPU compute.

When we compile the forward and backward passes of both PyTorch references with default \texttt{torch.compile}, throughput rises to 109.9 and 87.6 thousand tokens per second for the four-way and binary hybrids, respectively (reducing both host dispatch and memory-bound elementwise and copy traffic). Under this matched \texttt{torch.compile} execution, a $1.26\times$ speedup and 586\,MiB peak memory advantage persist (9,574.2 versus 10,160.7\,MiB), tracking the $1.32\times$ GPU device-time reduction. Across protocols, compiled QuadScan-Hybrid here is close to full-run eager 12-layer Dense FlashAttention-2 at 64M in Table~\ref{tab:lmfull} (111.7 thousand tokens per second), though Dense was not compiled or run in this microbenchmark.

\section{Generalization to longer sequences on supervised tasks}
A stack restores an earlier state when an item is removed, letting a model set aside an unfinished calculation and return to it later. By contrast, in a running permutation product, each operation changes the current ordering, which must be updated continuously at every step. We use both kinds of task to ask which behaviors a tree retains when the input grows.
\begin{figure}[!htbp]
\centering
\includegraphics[width=\linewidth]{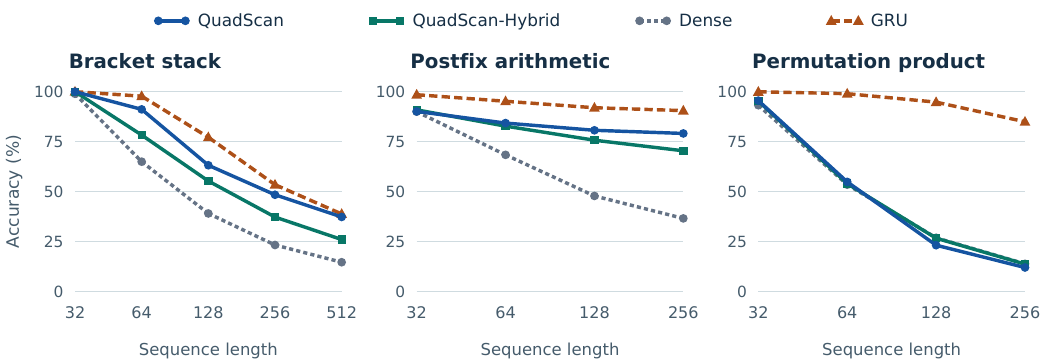}
\caption{\textbf{Accuracy (\%) as sequence length doubles.} Each curve starts at the training length of 32. Points show the mean over three seeds, using all scored positions. The bracket and arithmetic tasks require a stack. The permutation task requires the cumulative product of a sequence of permutations.}
\label{fig:probes}
\end{figure}

\paragraph{Three supervised tasks.}
For brackets, the input is a valid Dyck-2 prefix with a maximum stack depth of 16. After every symbol, the model reports the depth and the bracket type on top, or an empty stack. An opening bracket reveals the new top, whereas a closing bracket can expose a symbol seen many steps earlier. Table~\ref{tab:probe} and Figure~\ref{fig:probes} report aggregate accuracy over all scored positions, and we additionally stratify opening brackets, closing brackets, and closing brackets that expose a previously buried symbol in a matched three-seed rerun (Appendix~\ref{app:probes}, Table~\ref{tab:dyckstrat}).

For postfix arithmetic, numbers enter a stack and each operator combines the top two values modulo five. In the sequence $2\,\,3\,\,4\,\,{+}\,\,{\times}$, addition leaves 2 on top, then multiplication gives 4. We score only the operators.

For the third task, each token selects a permutation of five objects. The model reports the running product, one of 120 possible states ($5!$) in $S_5$. Such tasks distinguish fitting short sequences from learning a rule that extends to longer ones~\citep{liu2023shortcuts,yau2026psm}.

Every architecture in Tables~\ref{tab:probe}, \ref{tab:formalall}, and \ref{tab:dyckstrat} was trained from scratch as a six-layer residual network of width 192 (six attention heads where applicable; about 2.7M parameters). The hybrids place four mixer layers around two global attention layers at zero-based indices 2 and 4, and both QuadScan models use four-way trees. To match depth, width, and parameter count, the gated recurrent unit (GRU; \citealp{cho2014gru}) baseline uses six residual blocks of width 192 in which each block replaces attention with a unidirectional GRU layer (hidden size 192) and narrows its outer SwiGLU hidden width from 512 to 384 (2.67M versus 2.66M parameters for Dense; Table~\ref{tab:archconfig}).

\noindent\textbf{The clearest difference is on stacks.}
At length 32, both tree models exceeded 99.9\% on brackets and scored about 90\% on arithmetic. At the longest test lengths, the pure tree led the hybrid by 11.3 percentage points on brackets and 8.7 on arithmetic (Figure~\ref{fig:probes}). The ordering held in each of the three seeds. Both models also exceeded Dense, SWA-Hybrid, and GLA-Hybrid on these two tests.

Excluding the first 32 positions removes the portion of the input within the training length; restricting the score to positions beyond 32 preserves the result. On arithmetic, for example, the pure tree scored 77.7\%, the hybrid 67.9\%, and Dense 30.1\% (Appendix~\ref{app:probes}).

Stratifying Dyck-2 by bracket action at length 512 in a separate matched three-seed rerun sharpens this gap (Table~\ref{tab:dyckstrat}; because Table~\ref{tab:dyckstrat} is a distinct rerun from Table~\ref{tab:formalall}, overall aggregates vary slightly across runs, such as 38.1\% versus 37.4\% for QuadScan and 34.5\% versus 38.8\% for GRU). On closing brackets that leave a non-empty stack and therefore expose a previously buried symbol (237,345 positions across the 1,024 test sequences), all-tree QuadScan scored $29.8\pm 1.4$\% (35.4\% across all closing brackets) and QuadScan-Hybrid scored $19.0\pm 0.1$\%, versus $8.9\pm 2.2$\% for Dense, $7.9\pm 1.0$\% for SWA-Hybrid, and $8.2\pm 0.7$\% for GLA-Hybrid (with GRU and SharedPyramid both at 26.7\% and DeltaNet-Lite at 21.6\%). Restricting further to buried-symbol pops beyond the training length ($>32$), Dense (4.8\%), SWA-Hybrid (3.7\%), and GLA-Hybrid (4.0\%) fell near the 3.1\% uniform floor across the 32 non-empty stack states, whereas QuadScan-Hybrid held 15.4\% and all-tree QuadScan held 26.8\%. When the exposed symbol had been pushed at least 16 positions earlier, all-tree QuadScan ($13.7\pm 1.0$\%), DeltaNet-Lite ($13.4\pm 1.3$\%), and GRU ($12.9\pm 1.7$\%) were effectively tied within one standard deviation, well ahead of Dense ($6.0\pm 2.7$\%), GLA-Hybrid ($2.4\pm 0.4$\%), and SWA-Hybrid ($2.0\pm 0.1$\%). Across all leading models, exposed bracket-type accuracy remained far higher than exact joint depth-and-type recovery (85.3\% versus 29.8\% for QuadScan, 84.2\% versus 21.6\% for DeltaNet-Lite, and 81.5\% versus 26.7\% for GRU, compared with 60.4\%--62.5\% type accuracy for Dense, SWA-Hybrid, and GLA-Hybrid), pointing to depth drift as a primary failure mode. Training and evaluation share a maximum stack depth of 16, but longer random walks visit deeper states and longer retrieval spans more frequently (buried pops with span $\ge 16$ rise from 6.7\% at length 32 to 31.4\% at length 512); our span-stratified scores describe performance under this joint shift and do not isolate position, nesting depth, retrieval distance, and tree height $H$ independently.

\begin{samepage}
\noindent\textbf{A different result for permutations.}
At length 256, both tree models and Dense fell below 14\% on $S_5$, whereas the GRU retained 84.9\%. The GRU achieved the highest observed mean in every column of Table~\ref{tab:probe}, although its 1.4-percentage-point difference over all-tree QuadScan on brackets ($38.8\pm 3.7$ versus $37.4\pm 2.6$) is small relative to the reported variability. The tree's advantage over dense attention therefore depends on which state the model must retain.

\end{samepage}

\begin{table}[!htb]
\caption{\textbf{Mean accuracy (\%) $\pm$ sample standard deviation at the longest test length over three training seeds.} DeltaNet-Lite uses a gated delta update with a step size in $(0,2)$~\citep{yang2025gateddeltanet,grazzi2025unlocking}.}\label{tab:probe}
\centering\small
\setlength{\tabcolsep}{4pt}
\begin{tabular*}{0.95\linewidth}{@{\extracolsep{\fill}}lrrr@{}}
\toprule
Model & Brackets (512) & Arithmetic (256) & Permutations (256)\\
\midrule
\probeSummary
\bottomrule
\end{tabular*}
\end{table}

\section{What does the decoder keep?}
Once a group of four tokens is complete, later groups need only its summary. The decoder can reuse the space for the next group. Only the unfinished group at each level needs individual child vectors.

\noindent\textbf{Updating the tree one token at a time.}
Let $N$ denote the prompt (input) length and $C\geq N$ the reserved sequence capacity (for example, $C=N+G+8$ when generating $G$ tokens). We choose a fixed tree height $H$ with $4^H\geq C$. The decoder processes the $N$-token prompt one level at a time, then extracts the unfinished path. At each tree level it reserves four child slots and one parent context for the next token. One tree layer therefore stores $5H(d/2)$ numbers per sequence.

At each step the decoder reads the leaf context, then writes the current token into the next free slot. When a group fills, it sends a summary to the level above. A full group there repeats the process. The decoder then refreshes contexts down the newly opened path.

A carry through $k$ levels (i.e., passing a completed summary to the next level) adds $k$ upward and $k$ downward calls to $\Phi$. Every fourth token closes a group, every sixteenth closes two levels, and so on. The long-run average per layer approaches
\[
  1+2\sum_{k=1}^{\infty}4^{-k}=5/3
\]
calls per token. A single step can still take $O(H)$ calls. The tree state grows logarithmically with capacity $C$. The two global layers keep ordinary key and value (KV) caches, so the hybrid's total cache grows linearly.

\noindent\textbf{Where the memory goes.}
At 355M parameters, with eight 16K prompts, Dense reserved 12,342 MiB for KV state (Table~\ref{tab:stream}). Keeping only two of 24 global layers reduced that part to 1,028.5 MiB in every hybrid. All 22 tree layers together added 6.875 MiB, compared with 22 MiB for recurrent state and 88 MiB for sliding windows.

For example, the prompt plus the reserved continuation requires eight tree levels ($H=8$). With width 1,024 and two bytes per stored number, the batch needs $8\times22\times5\times8\times512\times2$ bytes for its trees.

The dense cache was therefore 11.9 times the size of the tree hybrid's cache. Most of that saving came from the layer schedule shared by the hybrids. The tree's contribution was to keep the additional state below 1\% of the total. At the same batch size, peak allocation decreased from 16,814 to 5,824\,MiB (65.4\%) relative to Dense.

\begin{table}[!htb]
\caption{\textbf{Streaming on an RTX 4090 at batch size eight.} Cache and peak allocated memory are in MiB. Prefill is in thousands of tokens per second and decode is in tokens per second across the batch. The 124M runs use trained checkpoints. The 355M timing runs use randomly initialized models of the specified shapes.}\label{tab:stream}
\centering\small
\setlength{\tabcolsep}{4pt}
\begin{tabular*}{0.96\linewidth}{@{\extracolsep{\fill}}llrrrr@{}}
\toprule
Model size and prompt & Architecture & Cache & Peak & Prefill & Decode\\
\midrule
124M, 32K & QuadScan-Hybrid & \textbf{1,544.7} & \textbf{7,851} & 217.5 & 673\\
 & Dense & 9,254.2 & 15,150 & 153.2 & 680\\
 & SWA-Hybrid & 1,572.4 & 8,350 & \textbf{260.7} & \textbf{1,353}\\
 & GLA-Hybrid & 1,549.9 & 10,290 & 186.6 & 1,010\\
\midrule
355M, 16K & QuadScan-Hybrid & \textbf{1,035.4} & \textbf{5,824} & 79.8 & 322\\
 & Dense & 12,342.0 & 16,814 & 74.6 & 473\\
 & SWA-Hybrid & 1,116.5 & 6,149 & \textbf{100.4} & \textbf{691}\\
 & GLA-Hybrid & 1,050.5 & 7,398 & 69.6 & 500\\
\bottomrule
\end{tabular*}
\end{table}

\begin{samepage}
\paragraph{Prompt processing and generation.}
At 124M with eight 32K prompts, the tree hybrid processed the prompt 1.42 times as fast as Dense. During generation the two delivered nearly the same throughput. SWA-Hybrid generated about twice as many tokens per second. At 355M and 16K, Dense also decoded faster than the tree hybrid.

\end{samepage}

\noindent\textbf{When memory limits the batch.}
At 16K, both the tree and sliding-window hybrids fit 32 sequences at 124M and 16 at 355M on a 24\,GB GPU. Dense ran out of memory in both cases. The recurrent hybrid fit the 355M case only. Appendix~\ref{app:stream} reports all 56 trials.

\noindent\textbf{Checking that the decoder preserves the prefix.}
At fixed height, the streaming and parallel paths present the same earlier children to each output slot. We verify FP32 logit equivalence on six-layer, width-128, four-head models with tied 256-token vocabularies (1.24M parameters, $B=2$) against a maximum absolute error threshold of $10^{-4}$ across 19 cases, all 19 of which passed: 9 parallel-forward versus streaming (prefill plus decode) cases across Dense ($35+17$), SWA-Hybrid ($10+22$, $45+25$, window 16), GLA-Hybrid ($58+18$, $128+15$), QuadScan ($70+22$, $H=4$), and QuadScan-Hybrid ($65+20$, $68+16$, $128+12$, $H=4$), plus 10 boundary-transition cases on QuadScan-Hybrid ($H=4$, capacity 256) comparing parallel prefill plus 12 decode steps against pure token-by-token streaming from position 0 at prompt lengths $N\in\{1,3,4,5,15,16,17,63,64,65\}$. Across all 19 IEEE FP32 CUDA cases (TF32 disabled), the largest observed absolute logit discrepancy was $6.43\times 10^{-6}$ (GLA-Hybrid, $58+18$); across all 14 QuadScan and QuadScan-Hybrid cases (four parallel-versus-streaming and ten boundary-transition cases), the largest observed discrepancy was $5.44\times 10^{-7}$ ($N=16+12$, with exact $0.0$ for $N\in\{1,3,4,5\}$ and $\le 4.99\times 10^{-7}$ across the four parallel-versus-streaming cases), while Dense and SWA-Hybrid stayed at or below $5.22\times 10^{-7}$. One additional BF16 test confirms greater than $5\times$ cache compression at 12 layers ($d=768, C=16{,}384, B=8, H=7$) and checks greedy generation output shape on six-layer QuadScan-Hybrid ($70+16, H=4$).

\section{Discussion}

A tree gives each position a summary of earlier spans. Global attention lets it revisit individual tokens. At 64M parameters, the largest change in perplexity came from combining these two ways to access the past. Once the two global layers were in place, changing the branching factor from two to four yielded a small, consistent perplexity edge ($0.53$ points at 4K) alongside clear systems gains.

In our 64M FineWeb-Edu experiment, four-way throughput was higher than binary throughput in every matched implementation, though the size of the advantage varied by backend. Across the five full 100M-token runs with symmetric Triton kernels, four-way branching trained $1.90\times$ as fast and reduced peak memory by 1,062.5\,MiB. In separate matched timing windows at 64M and 4K, speedups were $1.46\times$ in eager PyTorch, $1.89\times$ with symmetric Triton, and $1.26\times$ under \texttt{torch.compile} (where QuadScan-Hybrid reaches 109.9 thousand tokens per second). Across our symmetric-Triton scaling sweep, speedups stayed between $1.77\times$ and $2.01\times$, whereas the training-memory difference was negligible in the two activation-checkpointed settings of Table~\ref{tab:scaling} ($-2$ and $+5$\,MiB; Appendix~\ref{app:paired}). Profiling traces the persistent GPU compute gap to one-third fewer tree-internal slots (a $1.50\times$ reduction) and half as many sequential levels. At 124M parameters and 1B tokens, however, SWA-Hybrid and GLA-Hybrid still achieved lower raw text perplexity and faster eager decoding than QuadScan-Hybrid.

\subsection*{What does a tree retain?}
The pure tree retained more accuracy than the hybrid on both stack tasks as sequences grew. SharedPyramid, which also summarizes blocks, came within about two points of the pure tree (Table~\ref{tab:formalall}). These results suggest that grouping tokens into spans may help with nested computations.

The binary comparison tested text prediction; whether branching factor affects stack tracking remains open. A concrete next test on language models is variable shadowing in nested code: an outer variable $x$ is assigned 3, an inner scope assigns a local $x$ the value 7, and after the inner scope ends we ask whether the model recovers 3. Varying nesting depth and the number of intervening tokens separately would directly compare all-tree QuadScan against Dense, QuadScan-Hybrid, and a GRU.

\section{Conclusion}
Four-way grouping reduces three computations relative to a binary prefix tree at the same sequence length: it visits one-third fewer tree-internal slots per pass (a $1.50\times$ reduction in tree-internal multiply-accumulates), cuts whole-model forward matrix work by 7.5\% at 64M and 4K, and halves the number of sequential tree levels and launch barriers from $\lceil\log_2 N\rceil$ to $\lceil\log_4 N\rceil$. During autoregressive inference, pairing tree layers with two global attention layers relieves the KV-cache memory bottleneck of dense attention, reducing persistent cache size by more than $11\times$ at 355M and 16K so larger batches fit on a single 24\,GB GPU while keeping tree state below 1\% of total cache. Even so, a practitioner would still prefer SWA-Hybrid or GLA-Hybrid for lower raw language-modeling perplexity at 1B tokens and faster eager decoding, a recurrent model such as a GRU for non-hierarchical state tracking like permutation composition, or a dense Transformer when exact direct lookup at every layer outweighs cache limits. These results motivate evaluating the hybrid for batched processing of long inputs with short outputs under a fixed memory budget, whereas recovery of earlier states in nested code and structured records requires separate evaluation.

\clearpage
\bibliographystyle{plainnat}
\bibliography{references}

\clearpage
\appendix
\section*{Supplementary material}
\section{Language model experiments}\label{app:lm}
\noindent\textbf{Data and evaluation.}
We used the first two shards of the FineWeb-Edu 10BT sample~\citep{penedo2024fineweb}. Contains information from FineWeb-Edu (\texttt{HuggingFaceFW/fineweb-edu}), which is made available under the ODC Attribution License (ODC-By 1.0). We reserved the last 20,000 documents of the second shard, split equally between validation and test. The training pool contains up to 1.05B GPT-2 BPE tokens, with an end-of-text token after each document. For each seed we shuffled nonoverlapping chunks of 4,097 tokens and trained on 4,096 next-token targets per chunk without replacement. We selected the checkpoint with the lowest validation loss on 128 chunks. We scored 512 test chunks at 4K, 256 at 8K and, for the 1B runs, 64 at 16K. We use K for 1,024 positions.

\noindent\textbf{Training.}
The 64M, 124M and 355M configurations use widths 512, 768 and 1,024, with 8, 12 and 16 attention heads. We tie input and output embeddings. Each run used one RTX 4090 with BF16 autocast, AdamW $(0.9,0.95)$, gradient clipping at 1, weight decay 0.1 on non-embedding matrices and no dropout. We warmed up for 5\% of steps, then used cosine decay to 10\% of the peak rate. We accumulated 32,768 tokens per update at 64M and 65,536 otherwise. The 355M runs used activation checkpointing.

\noindent\textbf{Rate selection.}
Short runs compared peak rates of $0.6,1.0,1.5$ in units of $10^{-3}$ at 64M and 124M, and $0.3,0.6$ at 355M. The 1B runs reused the 124M selections. We added the 355M GLA-Hybrid run at the rate selected for the other four models. The 300M and 1B schedules started independently.

\begin{table}[!htb]
\caption{\textbf{Model dimensions and outer SwiGLU feed-forward widths.} Outer SwiGLU hidden widths are adjusted per block (rounded to multiples of 16) to match Dense's per-layer parameter budget within 0.2\%. Entries of the form $a / b$ denote non-global mixer layers ($a$) and global attention layers ($b$). Inner tree SwiGLU width inside $\Phi$ equals $d_t=d/2$ for all tree models.}\label{tab:archconfig}
\centering\small
\setlength{\tabcolsep}{3pt}
\begin{tabular*}{\linewidth}{@{\extracolsep{\fill}}lrrlr@{}}
\toprule
Scale ($L, d$, heads) & Global & $d_t$ & Architecture & Outer SwiGLU\\
\midrule
64M (12, 512, 8) & 4, 8 & 256 & QuadScan & 1,504 \\
 & & & QuadScan-Hybrid, Binary hybrid & 1,504 / 1,376 \\
 & & & RotCube-Hybrid & 1,712 / 1,376 \\
 & & & Dense and all other 64M models & 1,376 \\
\midrule
124M (12, 768, 12) & 4, 8 & 384 & QuadScan-Hybrid & 2,240 / 2,048 \\
 & & & RotCube-Hybrid & 2,560 / 2,048 \\
 & & & Dense, SWA-, GLA-, RotPyramid-Hybrid & 2,048 \\
\midrule
355M (24, 1024, 16) & 8, 16 & 512 & QuadScan-Hybrid & 2,976 / 2,720 \\
 & & & RotCube-Hybrid & 3,408 / 2,720 \\
 & & & Dense, GLA-, RotPyramid-Hybrid & 2,720 \\
\midrule
2.7M (6, 192, 6) & 2, 4 & 96 & QuadScan & 560 \\
 & & & QuadScan-Hybrid & 560 / 512 \\
 & & & RotCube-Hybrid & 640 / 512 \\
 & & & GRU (unidirectional, hidden 192) & 384 \\
 & & & SharedPyramid & 288 \\
 & & & Dense and all other 6-layer models & 512 \\
\bottomrule
\end{tabular*}
\end{table}

\begin{table}[!htb]
\caption{\textbf{Initial FineWeb-Edu survey.} Size counts millions of unique parameters. LR is in units of $10^{-3}$. Seed columns give 4K test perplexity. A dash indicates a single run. The last four columns average over available seeds. Rate is in thousands of training tokens per second, peak allocation in MiB.}\label{tab:lmfull}
\centering\small
\setlength{\tabcolsep}{3pt}
\renewcommand{\arraystretch}{1.04}
\begin{tabular*}{\linewidth}{@{\extracolsep{\fill}}lrrrrrrrr@{}}
\toprule
Architecture & Size & LR & Seed 0 & Seed 1 & Mean & 8K last 4K & Rate & Peak\\
\midrule
\multicolumn{9}{@{}l}{\textbf{64M \quad 12 layers, 100M tokens}}\\
\smallRows
\midrule
\multicolumn{9}{@{}l}{\textbf{124M \quad 12 layers, 300M tokens}}\\
\mediumRows
\midrule
\multicolumn{9}{@{}l}{\textbf{124M \quad 12 layers, 1B tokens}}\\
\longRows
\midrule
\multicolumn{9}{@{}l}{\textbf{355M \quad 24 layers, 100M tokens}}\\
\largeRows
\bottomrule
\end{tabular*}
\end{table}

\clearpage
\section{Paired binary and four-way experiment and kernel attribution}\label{app:paired}
In the initial 64M survey, QuadScan-Hybrid averaged 56.10 test perplexity across seeds 0 and 1 (Table~\ref{tab:lmfull}). We then ran the paired branching experiment with symmetric fused Triton attention kernels for both models, selecting learning rates on seed 0 and evaluating five held-out pairs on seeds 2 through 6 (the same held-out seed set used in the earlier unmatched comparison; Table~\ref{tab:pairedseeds}). Across seeds 2 through 6, QuadScan-Hybrid averaged 56.51 and the binary hybrid averaged 57.05.

\noindent\textbf{Model and training controls.}
Both models use 12 layers of width 512, with global attention at zero-based indices 4 and 8. Each tree layer operates at width 256 with four heads. Both versions share their operator across the two sweeps and all levels within a layer, and both use custom fused Triton SRAM kernels for group causal attention (plus the shared fused bilinear SiLU leaf gate). The binary operator has two learned attention biases per head and the four-way operator has nine, giving 63,697,488 and 63,697,768 parameters, respectively.

For each model we tried peak learning rates of $0.0006$, $0.0010$ and $0.0015$ for 460 updates. We chose the rate with the lowest validation loss at step 230 or 460. Both selected $0.0015$. Each full run used 3,052 updates of 32,768 tokens, or 100,007,936 tokens in total. We evaluated every 353 steps and at the last step. Test scores use the checkpoint with the lowest validation loss.

\begin{table}[!htb]
\caption{\textbf{Individual runs in the matched-Triton branching experiment.} Each row pairs models by initialization seed and data order. The first three groups give perplexity. The validation columns compare checkpoints at similar estimated matrix work (binary step 2,824 versus four-way step 3,052). Minutes cover the full training run.}\label{tab:pairedseeds}
\centering\small
\setlength{\tabcolsep}{4pt}
\begin{tabular*}{\linewidth}{@{\extracolsep{\fill}}lrrrrrrrr@{}}
\toprule
& \multicolumn{2}{c}{4K test} & \multicolumn{2}{c}{8K second half} & \multicolumn{2}{c}{4K validation} & \multicolumn{2}{c}{Minutes}\\
\cmidrule(lr){2-3}\cmidrule(lr){4-5}\cmidrule(lr){6-7}\cmidrule(l){8-9}
Seed & Binary & Four-way & Binary & Four-way & Binary & Four-way & Binary & Four-way\\
\midrule
\seedRows
\bottomrule
\end{tabular*}
\end{table}

\noindent\textbf{Paired analysis and forward work.}
For each seed we subtract the four-way test perplexity from the binary test perplexity and form a two-sided 95\% Student $t$-interval with four degrees of freedom (half-width $2.776\,s/\sqrt{5}$). Our prespecified criterion for a practically useful advantage at 4K requires both a mean difference of at least one point and an interval excluding zero. For a complete tree with $N$ leaves and branching factor $a$, each sweep processes $(N-1)/(a-1)$ groups. Counting $7aw^2 + a(a+1)w$ multiply-accumulates per group at width $w=d/2$ plus projections, outer feed-forward layers, global layers and vocabulary head yields 334.48 billion forward MACs per sequence for binary and 309.45 billion for four-way (binary step 2,824 matches four-way step 3,052 within 0.02\%).

\noindent\textbf{Training time, kernel attribution and scaling.}
Across the five matched-Triton runs on RTX 4090 GPUs (PyTorch 2.11.0, CUDA 13.0, Triton 3.6.0), binary throughput ranged from 22,929 to 23,198 tokens per second and four-way ranged from 43,372 to 44,047. An earlier five-seed comparison in which binary used PyTorch tensor attention produced consistent perplexity (57.16 versus 56.51; mean difference 0.649, 95\% interval $[0.296,1.001]$) at 18,294 versus 43,759 tokens per second ($2.39\times$). Fusing binary attention accelerated binary by $1.26\times$ (91.1 to 72.3 minutes) and left a matched $1.90\times$ speedup across full runs.

Tables~\ref{tab:attribution} and~\ref{tab:scaling} summarize our synthetic-batch matched control ($B=2, N=4{,}096$, four microsteps per 32,768-token update, 8,192 tokens per microstep) and symmetric-Triton scaling sweep. Eager cells in Table~\ref{tab:attribution} run five model/optimizer rebuilds (6 warm-up, 16 timed updates); \texttt{torch.compile} cells compile once with default settings (loss, clipping, and optimizer outside), warm up for 10 updates, and time five successive 16-update windows on refreshed batches (SDs measure window-to-window variation). Table~\ref{tab:scaling} runs three eager rebuilds per cell (5 warm-up, 12 timed updates). On isolated attention sweeps ($N=4{,}096, B=2$, fwd+bwd), fusing binary attention cut latency from 8.35 to 3.00\,ms ($2.78\times$), and fusing four-way cut it from 8.06 to 1.51\,ms ($5.33\times$, or $1.99\times$ faster than fused binary). On a single mixer layer, symmetric Triton four-way ran $1.91\times$ faster with SwiGLU (20.08 versus 38.29\,ms) and $2.02\times$ faster without it (11.69 versus 23.57\,ms).

\begin{table}[!htb]
\caption{\textbf{Matched-implementation control (64M, 4K, 5 trials per cell).} Synthetic-batch training on one RTX 4090 (BF16, AdamW, $B=2$, $N=4{,}096$, four microsteps per 32,768-token update, 8,192 tokens per microstep). Throughput is mean $\pm$ sample SD in tokens per second; ms/microstep is mean update time divided by four (equivalently $8{,}192$ divided by throughput); MiB saved is peak memory reduction favoring four-way.}\label{tab:attribution}
\centering\small
\setlength{\tabcolsep}{2.5pt}
\begin{tabular*}{\linewidth}{@{\extracolsep{\fill}}lrrrrrr@{}}
\toprule
& \multicolumn{2}{c}{Throughput (tok/s)} & \multicolumn{2}{c}{ms/microstep} & & MiB\\
\cmidrule(lr){2-3}\cmidrule(lr){4-5}
Backend comparison & Binary & Four-way & Binary & Four-way & Speedup & saved\\
\midrule
\attributionRows
\bottomrule
\end{tabular*}
\end{table}

\begin{table}[!htb]
\caption{\textbf{Symmetric-Triton scaling sweep (3 trials per cell).} Both models use fused Triton attention across sequence length, batch size, pure-tree (12:0) vs.\ hybrid (10:2/22:2), and 64M--355M scale; checkpointed runs (ckpt) recompute activations. Uncheckpointed $B=4$, 4K OOMed for both models.}\label{tab:scaling}
\centering\small
\setlength{\tabcolsep}{4pt}
\begin{tabular*}{\linewidth}{@{\extracolsep{\fill}}lrrrr@{}}
\toprule
Configuration & Binary tok/s & Four-way tok/s & Speedup & Peak MiB saved\\
\midrule
\scalingRows
\bottomrule
\end{tabular*}
\end{table}

\noindent\textbf{Numerical checks and exclusions.}
In our earliest tuning sweep, the binary model's root gradients were finite, but the FP32 calculation of their norm overflowed and clipping zeroed the gradients. We excluded those six trials and recomputed any nonfinite norm in FP64 before clipping. In the matched-Triton rerun, each binary run required one FP64 norm retry, while four-way runs required none. All six tuning trials and ten full runs finished without divergence.

\section{Task definitions and additional comparisons}\label{app:probes}
\noindent\textbf{Training and selection.}
We used six layers of width 192 with six heads, about 2.7M parameters, and global layers at zero-based indices 2 and 4 in the hybrids (outer SwiGLU widths appear in Table~\ref{tab:archconfig}). The SWA window was eight. Each task used 65,536 training, 2,048 validation and 2,048 test sequences at length 32, plus 1,024 sequences at each longer length. We sampled batches of 256 with replacement for 2,500 steps on brackets, 3,000 on arithmetic and 5,000 on permutations. For each task and architecture we chose the peak AdamW rate from $\{0.5,1.0,1.8\}\times10^{-3}$ using seed 0 validation accuracy. We retained that run and trained seeds 1 and 2 at the chosen rate. Each run used its best validation checkpoint, evaluated every 500 steps. The 165 runs comprise 99 rate trials and 66 further runs.

\noindent\textbf{Generators.}
Brackets open or close with equal probability except at depth 0 or 16, where only one action is valid. A new bracket has a uniformly random type. Arithmetic pushes a value drawn uniformly from 0 through 4 with probability 0.52 when the stack permits either action. It must push below depth two and reduce at depth eight. Operators are uniform over $a+b$, $a-b$, $ab$ and $2a+3b+ab+1$ modulo five, with $b$ on top. For $S_5$ we sample uniformly from the identity, $(0\,1)$, $(3\,4)$, $(0\,2)$, $(0\,1\,2\,3\,4)$ and its inverse. Each step composes the running product on the right with the sampled permutation.

\begin{table}[!htb]
\caption{\textbf{Accuracy (\%) at the training length and the longest test length.} The tail excludes the first 32 positions of the longer inputs. Brackets aggregate all scored positions (opening and closing together; stratified closing-bracket scores appear in Table~\ref{tab:dyckstrat}). Arithmetic uses only operator positions. Values are three-seed means rounded to one decimal.}\label{tab:formalall}
\centering\small
\setlength{\tabcolsep}{4pt}
\begin{tabular*}{\linewidth}{@{\extracolsep{\fill}}lrrrrrrrrr@{}}
\toprule
& \multicolumn{3}{c}{Brackets} & \multicolumn{3}{c}{Arithmetic} & \multicolumn{3}{c}{Permutations}\\
\cmidrule(lr){2-4}\cmidrule(lr){5-7}\cmidrule(l){8-10}
Architecture & 32 & 512 & Tail & 32 & 256 & Tail & 32 & 256 & Tail\\
\midrule
\formalRows
\bottomrule
\end{tabular*}
\end{table}

\begin{table}[!htb]
\caption{\textbf{Stratified Dyck-2 accuracy (\%) at length 512.} Separate matched three-seed rerun using the same cached dataset, selected learning rates, and seeds as Table~\ref{tab:formalall} (two 128-sequence microbatches per 256-sequence update; keep distinct from Table~\ref{tab:formalall} aggregates). Open scores opening brackets; Close scores all closing brackets; Buried restricts to closing brackets leaving a non-empty stack (exposing a previously buried symbol, 237,345 positions); Buried tail excludes the first 32 positions (227,024 positions); Span $\ge 16$ restricts to buried symbols pushed at least 16 positions earlier (74,582 positions); Buried type measures exact exposed bracket-type match on buried pops (chance 50\%). Scores reflect the natural length-512 depth and span distribution rather than independent control of position, depth, span, and tree height $H$. Values are three-seed means rounded to one decimal.}\label{tab:dyckstrat}
\centering\small
\setlength{\tabcolsep}{3.5pt}
\begin{tabular*}{\linewidth}{@{\extracolsep{\fill}}lrrrrrrr@{}}
\toprule
Architecture & All & Open & Close & Buried & Buried tail & Span $\ge 16$ & Buried type\\
\midrule
\dyckStratRows
\bottomrule
\end{tabular*}
\end{table}

\noindent\textbf{Zero-shot evaluation of the 124M checkpoints.}
LAMBADA scores an exact greedy match on all tokens of the last word~\citep{paperno2016lambada}. We rank choices by log likelihood per character on the first 2,000 HellaSwag validation items~\citep{zellers2019hellaswag} and the ARC-Easy test set~\citep{clark2018arc}. WinoGrande scores the common suffix given each candidate~\citep{sakaguchi2020winogrande}. We sorted continuations by length and padded each batch to a multiple of four. This can change the tree height across batches. The scores describe these checkpoints under that batching rule.

\begin{table}[!htb]
\caption{\textbf{Zero-shot accuracy (\%) after 1B training tokens.} Each model has one training seed. The largest observed scores split across three architectures. The saved totals do not give paired item-level uncertainty.}\label{tab:downstream}
\centering\small
\setlength{\tabcolsep}{4pt}
\begin{tabular*}{0.95\linewidth}{@{\extracolsep{\fill}}lrrrr@{}}
\toprule
Architecture & LAMBADA & HellaSwag & ARC-Easy & WinoGrande\\
Items & 5,153 & 2,000 & 2,376 & 1,267\\
\midrule
QuadScan-Hybrid & \textbf{20.90} & \textbf{35.50} & 43.77 & 50.12\\
Dense & 19.37 & 34.15 & \textbf{44.44} & 50.43\\
SWA-Hybrid & 20.01 & 34.75 & 44.36 & 50.99\\
GLA-Hybrid & 19.06 & 34.65 & 43.48 & \textbf{51.30}\\
\bottomrule
\end{tabular*}
\end{table}

\begin{samepage}
\noindent\textbf{Other mixers in Tables~\ref{tab:lmfull}, \ref{tab:formalall}, and \ref{tab:dyckstrat}.}
RotCube mixes the current token with one at a power-of-two offset~\citep{takashita2026rotcube}. RotPyramid adds a delayed summary of earlier blocks. Its differential variant uses differential attention~\citep{ye2025difftransformer} in the two global layers. Rot-QuadScan pairs shifts with a tree that omits the internal feed-forward network. SharedPyramid reuses attention weights within blocks and across their pooled summaries, then adds a delayed broadcast and gated links to earlier blocks.

\end{samepage}

\section{Streaming measurements and verification}\label{app:stream}
We used eager PyTorch 2.11.0 with CUDA 13.0 on one RTX 4090. Each trial used random token IDs, a warm-up prefill and eight decode steps, then one timed prefill and a greedy continuation. We synchronized the GPU at timing boundaries. $B$ is batch size, $N$ is prompt length and $G$ is the number of generated tokens per sequence. The decoder allocates for $C=N+G+8$ and uses $H=\max(6,\lceil\log_4 C\rceil)$. QH, SWA and GLA denote the three hybrids. The 355M group measures execution with random weights. An \textsc{oom} entry indicates that the trial exhausted GPU memory.

\noindent\textbf{Implementation and training cost.}
On a six-layer, 52M-parameter training benchmark at 16K, an earlier full-width eager prototype processed 75.0 thousand tokens per second and the half-width tree processed 115.8 thousand. We report median step times over ten updates after three warm-up steps. Those earlier prototypes also differed in positional encoding and kernel fusion; matched-implementation comparisons appear in Section~\ref{sec:branching} and Appendix~\ref{app:paired}.

\begin{table}[!htb]
\caption{\textbf{Memory in MiB.} Cache counts per-layer state tensors. Peak includes weights, caches and temporary allocations. Tree and attention caches use BF16. The recurrent matrix uses FP32.}\label{tab:streamMemory}
\centering\small
\setlength{\tabcolsep}{3pt}
\renewcommand{\arraystretch}{1.045}
\begin{tabular*}{\linewidth}{@{\extracolsep{\fill}}rrr rrrr rrrr@{}}
\toprule
& & & \multicolumn{4}{c}{Persistent cache} & \multicolumn{4}{c}{Peak allocation}\\
\cmidrule(lr){4-7}\cmidrule(l){8-11}
$B$ & $N$ & $G$ & Dense & QH & SWA & GLA & Dense & QH & SWA & GLA\\
\midrule
\multicolumn{11}{@{}l}{\textbf{124M, 12 layers}}\\
\mediumMemory
\midrule
\multicolumn{11}{@{}l}{\textbf{355M, 24 layers}}\\
\largeMemory
\bottomrule
\end{tabular*}
\end{table}
\begin{table}[!htb]
\caption{\textbf{Throughput across the batch.} Prefill counts prompt tokens. Decode counts generated tokens and includes greedy token selection. Each cell reports a single timed trial.}\label{tab:streamSpeed}
\centering\small
\setlength{\tabcolsep}{3pt}
\renewcommand{\arraystretch}{1.045}
\begin{tabular*}{\linewidth}{@{\extracolsep{\fill}}rrr rrrr rrrr@{}}
\toprule
& & & \multicolumn{4}{c}{Prefill (thousand tokens/s)} & \multicolumn{4}{c}{Decode (tokens/s)}\\
\cmidrule(lr){4-7}\cmidrule(l){8-11}
$B$ & $N$ & $G$ & Dense & QH & SWA & GLA & Dense & QH & SWA & GLA\\
\midrule
\multicolumn{11}{@{}l}{\textbf{124M, 12 layers}}\\
\mediumSpeed
\midrule
\multicolumn{11}{@{}l}{\textbf{355M, 24 layers}}\\
\largeSpeed
\bottomrule
\end{tabular*}
\end{table}

\end{document}